\documentclass[letterpaper, 10 pt, journal]{IEEEtran}

\usepackage{amsthm}

\makeatletter
\def\input@path{{./}{arxiv/}}
\makeatother

\usepackage[dvipsnames]{xcolor}

\usepackage{graphics} 
\usepackage{amsmath} %
\usepackage{amssymb}  %
\usepackage{tablefootnote}
\usepackage{threeparttable}
\usepackage{tikz}

\usepackage{amsmath}
\usepackage{amssymb}

\usepackage{hyperref}       %
\usepackage{url}            %
\usepackage{booktabs}       %
\usepackage{amsfonts}       %
\usepackage{nicefrac}       %
\usepackage{lipsum}
\usepackage{tabularx} %
\usepackage{amsmath}  %
\usepackage{graphicx,dblfloatfix} %
\usepackage{multirow}

\usepackage{cite} %
\usepackage{titlesec}
\usepackage{mathtools, amssymb, nccmath}
\usepackage{algorithm}
\usepackage{algorithmic}
\usepackage{multicol}

\usepackage{enumitem}
\usepackage{float}
\usepackage{mathtools}
\usepackage{amsmath,amsfonts,amssymb}
\usepackage{cmll}
\usepackage{tensor}
\usepackage{booktabs}
\usepackage{tabularx}
\usepackage{makecell}

\usepackage[font=small,skip=5pt]{caption}
\usepackage[]{xcolor}

\newcolumntype{Z}{ >{\centering\arraybackslash}X }

\newcommand{\crff}{\,\overline{\!\times\!}{}^{\,*}}

\newcommand{\M}{\mathcal{M}}
\newcommand{\F}{\mathbf{F}}
\newcommand{\I}{\mathcal{I}}

\newcommand{\crf}{\times^*}
\newcommand{\crm}{\times}
\newcommand{\T}{^\top}

\newcommand{\w}{\mathbf{w}}

\newcommand{\R}{\mathbb{R}}
\newcommand{\C}{\vC}
\newcommand{\D}{\mathbf{D}}

\renewcommand{\H}{\vH}

\newcommand{\XM}[2]{ \tensor[^{#1}]{\mathbf{X}}{_{#2}}}

\newcommand{\greekvec}[1]{\boldsymbol{#1}}

\newcommand{\B}{\mathbf{B}{}}
\renewcommand{\C}{\mathbf{C}}
\renewcommand{\M}{\mathbf{M}}
\newcommand{\X}{\mathbf{X}}

\renewcommand{\I}{\mathbf{M}}
\newcommand{\g}{\mathbf{g}}
\newcommand{\q}{{\mathsf{q}}}

\renewcommand{\u}{\mathbf{u}}

\newcommand{\f}{\mathbf{f}}
\newcommand{\z}{\mathbf{z}}
\newcommand{\h}{\mathbf{h}}

\renewcommand{\v}{\mathbf{v}}
\renewcommand{\t}{\mathbf{t}}

\renewcommand{\H}{\mathbf{H}}
\renewcommand{\a}{\mathbf{a}}

\newcommand{\btau}{\boldsymbol{\tau}}
\newcommand{\qd}{{\dot{\q}}}
\newcommand{\qdd}{{\ddot{\q}}}

\newcommand{\bq}{\mathbf{q}}
\newcommand{\bqd}{\dot{\bq}}
\newcommand{\bqdd}{\ddot{\bq}}

\newcommand{\Ppsi}{\greekvec{\Psi}}
\newcommand{\Ppsid}{\dot{\Ppsi}}
\newcommand{\Ppsidd}{\ddot{\Ppsi}}

\newcommand{\red}[1]{{\color{black}#1}}
\newcommand{\purple}[1]{{\color{purple}#1}}
\newcommand{\blue}[1]{{\color{blue}#1}}

\renewcommand{\S}{\mathbf{S}}

\newcommand{\Sd}{\,\dot{\!\S}}

\newcommand{\pv}{\mathsf{v}}

\newcommand{\llambda}{\boldsymbol{\lambda}}
\newcommand{\mmu}{\boldsymbol{\mu}}
\newcommand{\blambda}{\boldsymbol{\lambda}}

\newcommand{\p}[1]{{p(#1)}}

\newcommand{\st}[1]{\nu_{#1}}
\newcommand{\stb}[1]{\overline{\nu}_{#1}}

\DeclareMathOperator{\ID}{ID}
\DeclareMathOperator{\FD}{FD}

\newcommand{\vomega}{\boldsymbol{\omega}}
\newcommand{\vv}{\boldsymbol{v}}

\newcommand{\tmp}[2]{ \t_{#1,#2} } 
\newcommand{\Jac}[2]{\frac{\partial #1}{\partial#2}}

\newcommand{\Hess}[3]{\frac{\partial^2 #1}{\partial#2 \partial #3}}

\newcommand{\HessD}[2]{\frac{\partial^2 #1}{\partial#2 ^2}}

\newcommand{\Uupd}{\dot{\boldsymbol{\Upsilon}}}
\newcommand{\Oomega}{\boldsymbol{\Omega}}

\newcommand{\pluseq}{\mathrel{+}=}

\newcommand{\IC}{\breve{\M}}
\newcommand{\MC}{\breve{\M}}
\newcommand{\fC}{\breve{\f}}

\newcommand{\BC}{\breve{\B}}
\newcommand{\DC}{\breve{\D}}

\newcommand{\BCT}[1]{\BC{}_#1\T}
\newcommand{\DCT}[1]{\DC{}_#1\T}

\usepackage{setspace}

\newcommand{\glob}[1]{\mathsf{#1}}

\renewcommand{\u}{\mathbf{u}}

\newcommand{\gA}{\glob{A}}
\newcommand{\gB}{\mathsf{B}}
\newcommand{\gBC}{\breve{\gB}}

\newcommand{\gD}{\mathsf{D}}
\newcommand{\gDC}{\breve{\gD}}

\newcommand{\gF}{\mathsf{F}}
\newcommand{\gf}{\mathsf{f}}

\newcommand{\gH}{\mathsf{H}}
\newcommand{\gI}{\mathsf{M}}

\newcommand{\gIC}{ \breve{\mathsf{M}} }
\newcommand{\gMC}{ \breve{\mathsf{M}} }

\newcommand{\gM}{\mathsf{M}}

\newcommand{\gS}{\mathsf{S}}

\newcommand{\gV}{\mathsf{V}}
\newcommand{\gOmega}{\mathsf{\Omega}}

\newcommand{\gv}{\mathsf{v}_{\rm J}}

\newcommand{\eye}{\mathsf{1}}

\newcommand{\gW}{\mathsf{W}}
\newcommand{\gY}{\mathsf{y}}

\newcommand{\gy}{\mathsf{y}}

\newcommand{\gt}{\mathsf{t}}

\newcommand{\gZ}{\mathsf{Z}}

\newcommand{\gUpd}{\dot{\mathsf{\Upsilon}}}

\newcommand{\bone}{\mathbf{1}}

\newcommand{\vf}{\boldsymbol{f}}

\graphicspath{{./}{arxiv/}}

\newcommand{\anon}[2]{#2}
\DeclareMathOperator{\AD}{AD}

\begin{document}

\title{\Huge Second-Order Rigid-Body Dynamics Derivatives: A Recursive Method for the Vector-Tensor Product}

\author{\anon{Anonymous Authors}{Shubham Singh, John N.~Nganga, Patrick M.~Wensing}\\ \vspace{-15px}}

\markboth{Pre-print Notes: \today}
{Singh \MakeLowercase{\textit{et al.}}: Second-Order Rigid-Body Dynamics Derivatives}

\maketitle

\begin{abstract}
Trajectory optimization and other methods that optimize under dynamics constraints often require second derivatives of the rigid-body dynamics. For inverse dynamics, the full second-order derivatives form a rank-three tensor with $O(Nd^2)$ nonzero entries for a system with $N$ bodies and a kinematic tree of depth~$d$. However, optimization typically only needs the product of this tensor with a fixed vector of multipliers. This paper presents a recursive algorithm that computes this vector-tensor product for inverse dynamics in $O(Nd)$, without ever forming the tensor itself, and extends it to forward dynamics via the chain rule. The algorithm is derived using a global factorization of the equations of motion. For the 50-DoF Talos robot, it is ${\approx}16\times$ faster than the full second-order tensor method for inverse dynamics and ${\approx}60\times$ faster for forward dynamics.
\end{abstract}

\IEEEpeerreviewmaketitle

\vspace{-10px}
\section{Introduction}

Rigid-body dynamics algorithms have long played an important role in model-based control and trajectory optimization for robotic systems (see, e.g., \cite{LuhWalkerPaul80b, LillyOrin90, Niemeyer91}). During optimization, efficient derivatives of rigid-body dynamics are a key component for minimizing the overall time requirements. Original developments from the 1980s and 90s \cite{Balafoutis86,Murray89,Li90computational, JainRodriguez93} have continued to improve via extensions to account for more complex robot topologies \cite{Bobrow01} and joint structures \cite{Ayusawa17,ayusawa2018comprehensive}, as well as for improved efficiency \cite{carpentier2018analytical,Singh22}. The vast majority of the existing work on rigid-body derivatives algorithms has focused on the case of first-order derivatives with respect to state and control, although a subset of other work has considered full-second-order methods \cite{lee2005newton,nganga2021accelerating} to further accelerate optimization and improve its convergence properties. 

There have been many other relevant works that contributed high-order derivatives of robot kinematics or dynamics with respect to variables other than those considered here. Mueller presented a method to compute high-order time derivatives of kinematics and inverse dynamics \cite{muller2020n}, and presented high-order kinematics derivatives (with respect to state variables) \cite{Mueller19}. Samy et al. \cite{Samy21} generalizes \cite{Ayusawa17,ayusawa2018comprehensive} to compute the Jacobian of generic functions of state and joint acceleration, as well as the Jacobian of generic high-order time derivatives of such functions  (e.g., it could give the derivatives of the torque-jerks w.r.t.~joint angles). 

In this work, we are interested in second-order derivatives associated with the inverse and forward dynamics with respect to state (e.g., joint angles and rate). Recursive second-order dynamics derivatives have been reported by de Jong et al.~\cite{Mueller21} and Lee et al.~\cite{lee2005newton}, as well as in \anon{}{our own} prior work~\cite{Singh2024}. De Jong et al.~consider generic higher-order derivatives of local dynamic balance conditions that appear in linkages, which are not directly related to the derivatives of the inverse dynamics for open-chain mechanisms. Lee et al.~uses a forward accumulation of the chain rule to compute the second-order derivatives of joint torques and kinematics. \anon{Prior}{Our prior} work~\cite{Singh2024} provides recursive algorithms for the complete second-order partial-derivative tensors of both the inverse and forward dynamics. To contrast, and as a motivation for the current work, there are many cases in optimization where the dynamics serve as a constraint, and so the second-order derivatives of the dynamics are only needed in certain directions (as encoded by Lagrange multipliers). Another use case is in Differential Dynamic Programming \cite{nganga2021accelerating}, wherein the second-order dynamics derivatives are contracted with the co-state vector. 

To make this more precise, consider an open-chain rigid-body system. The state variables are the configuration $\q \in \mathcal{Q}$ (with $\mathcal{Q}$ the configuration manifold) and a vector of generalized speeds $\qd\in \mathbb{R}^n$ where $n$ is the number of degrees of freedom (DoFs). Note that since $\q\in\mathcal{Q}$ and $\qd \in \mathbb{R}^n$, while $\qd$ uniquely determines the tangent velocity in  $\mathsf{T}_{\q} \mathcal{Q}$, it is not always the time derivative of $\q$ in the usual sense. The control variable is the generalized torque vector $\btau \in \mathbb{R}^n$. The equation of motion, also called the Inverse Dynamics (ID), is given by 
 \begin{align}
    \btau &= \H(\q)\qdd+ \C(\q,\qd)\qd + \g(\q)
    \label{inv_dyn} \\
&= \ID({\rm model},\q,  \qd, \qdd)
    \label{inv_dyn_model}
\end{align}
where $\H \in \R^{n \times n}$ is the mass matrix, $\C \in \R^{n \times n}$ is a Coriolis matrix, $\g \in \R^{n}$ is the vector of generalized gravitational forces. The associated Forward Dynamics (FD) instead returns the acceleration produced by a given torque,
\begin{align}
    \qdd &= \H^{-1}(\q)\left( \btau - \C(\q,\qd)\qd - \g(\q) \right) \nonumber \\
    &= \FD({\rm model},\q,\qd,\btau).
    \label{fwd_dyn}
\end{align}
Herein, we are interested in the second-order derivatives of $\llambda\T \ID({\rm model},\q,  \qd, \qdd)$ with respect to $\q$, $\qd$, and $\qdd$, where $\llambda$ is a fixed vector (e.g., a Lagrange multiplier or co-state). Building on the theoretical results of \cite{nganga2021accelerating}, the same algorithm further yields the analogous second-order directional derivatives of $\llambda\T \FD$ with respect to both the state $(\q,\qd)$ and the control $\btau$ (Section~\ref{sec:fd_so}).

The contribution of this paper is to provide analytical formulas for these second-order derivatives, as well as a recursive algorithm to compute them with complexity $O(Nd)$, where $N$ is the number of bodies and $d$ is the depth of the kinematic connectivity tree. In contrast to our prior approach of forming the full second-order tensor at a cost of $O(Nd^2)$ \cite{Singh2024}, the proposed method contracts the tensor with $\llambda$ as it is computed, and the same machinery extends to the second-order directional derivatives of the forward dynamics at a cost of $O(N^3)$. The algorithm enjoys a great deal of structure in common with the most competitive algorithms for the first-order derivatives of $\ID$ \cite{JainRodriguez93,carpentier2019pinocchio,Singh22}, and is applicable to robots with joints whose configurations evolve on a subgroup of $SE(3)$. \anon{}{This algorithm, except for the mixed $\q$--$\qdd$ partials (which follow from first-order $\ID$ partials), also appeared originally in the 2025 dissertation of Nganga~\cite{nganga2025thesis}.} A derivation and supporting {\sc Matlab} code are provided to document the algorithm, and a C++ implementation within Pinocchio \cite{carpentier2019pinocchio} is benchmarked against automatic-differentiation and full-tensor baselines. 

\section{Background}
\label{sec:pd_rbd}

\subsection{Spatial Vector Algebra (SVA)}
\label{iden_defn}

\subsubsection{Notation} We use Spatial Vector Algebra~\cite{Featherstone08}. Spatial vectors (lower-case bold, e.g., $\a$) are 6D vectors that combine the angular and linear parts of a rigid-body motion, such as velocity or acceleration, or of a force, such as force or momentum. Matrices are capitalized bold (e.g., $\boldsymbol{A}$). Spatial vectors may be expressed in the ground frame or in a body (local) frame, e.g., ${}^{k}\v_{k}$ is the velocity of body $k$ in its own frame.
All derivations are carried out in body (local) coordinates, while final Algorithms avoid frame transforms, with all spatial vectors assumed expressed in the ground frame.

The spatial cross products for motion and force vectors are
\begin{align}
    \v \times &= \begin{bmatrix}
       \vomega  \times & \bf{0}  \\
       \vv \times &  \vomega \times
    \end{bmatrix}
    \label{cross_defn}
&
    \v \times^* &= \begin{bmatrix}
        \vomega \times & \vv \times  \\
        \bf{0} &  \vomega \times
    \end{bmatrix}
\end{align}
where $\vomega \times$ is the 3D cross-product matrix and $(\v \times) \u$ is the rate of change of $\u$ when moving with spatial velocity $\v$. The operator $\crff$ swaps the order of the cross product: $(\f \crff) \v = (\v \times^*) \f$~\cite{echeandia2021numerical}.

\vspace{1ex}
\subsubsection{Connectivity} 
\begin{figure}[tb]
\centering
\includegraphics[width=.75 \columnwidth]{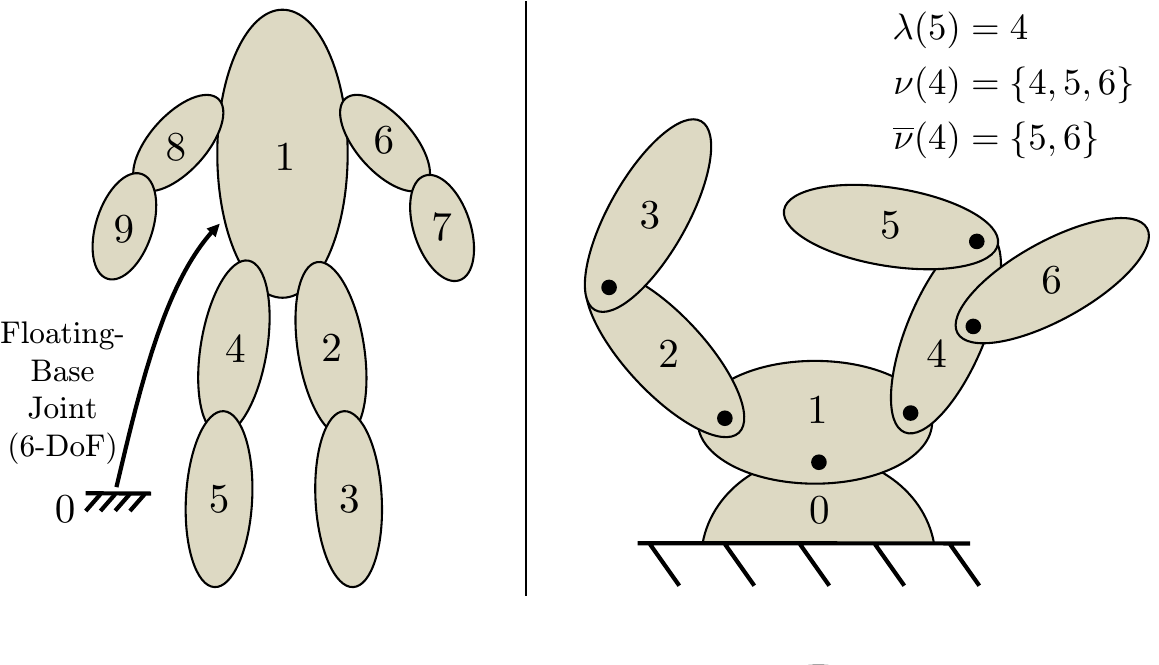}
\caption{Body numbering and notation examples with floating- and fixed-base systems.}
\label{link_fig}
\vspace{-5px}
\end{figure}

An open-chain kinematic tree with serial or branched connectivity (Fig.~\ref{link_fig}) is considered with $N$ links connected by joints, each with up to 6 DoF. Body $i$'s parent toward the root of the kinematic tree is denoted as $\p{i}$. $\st{i}$ denotes the set of bodies in the subtree rooted at body $i$, while $\stb{i}$ denotes the set of bodies in $\st{i}$ excluding the body $i$ . We define $i \preceq j$ if body $i$ is in the path from body $j$ (inclusive) to the base. 

We consider joints whose configurations form a subgroup of \textit{SE}(3). For a prismatic or revolute joint, $\bq_i,\bqd_i\in \mathbb{R}$. For a spherical joint, $\bq_i \in SO(3)$ and $\bqd_i = {}^i \vomega_{i/\p{i}} \in \R^3$ is the relative angular velocity. For a free joint, $\bq_i \in SE(3)$ and $\bqd_i = {}^i \v_{i/\p{i}} \in \R^6$. Neighboring velocities satisfy $\v_i = \XM{i}{p(i)} \v_\p{i} + \S_i \bqd_i$, where $\XM{i}{p(i)}$ is a spatial transform and $\S_i$ is the joint motion subspace matrix~\cite{Featherstone08}.  The local time derivative $\mathring\S_i$ \cite{Featherstone08} is assumed zero such that $\Sd{}_i = \v_i \times \S_i$ is then its rate of change due to the moving local frame.

\subsubsection{Dynamics} The net spatial force on body $k$ is given by the spatial equation of motion~\cite{Featherstone08}
\begin{equation}
\f_{k}= \I_{k}\a_{k} + \v_{k} \times^*\I_{k} \v_{k}
\label{eq:spatial_eom}
\end{equation}
where $\I_{k}$ is its spatial inertia and $\a_{k}$ is its spatial acceleration. Via the RNEA, the joint torques are
\begin{equation}
\btau_i = \S_i\T \fC_i, \qquad \fC_i=\textstyle\sum_{k \succeq i} \f_{k}
\label{eq:rnea_tau}
\end{equation}
where $\fC_i$ is the spatial force transmitted across joint $i$. Section~\ref{sec:global} restates these in stacked form. We ignore gravity, since it can be included in all final algorithms through an acceleration bias on the base.

For motion optimization, it is of interest to consider derivatives of $\llambda\T \ID( {\rm model}, \q,\qd,\qdd)$. As shown in \cite{nganga2021accelerating}, this quantity can be computed as
\begin{equation}
\llambda\T \ID( {\rm model}, \q,\qd,\qdd) = \textstyle\sum_i \w_i\T \left( \I_i \a_i + \v_i \crf \I_i \v_i \right)
\label{eq:modid}
\end{equation}
where $\w_i = \sum_{j \preceq i} \S_j \blambda_j$ is a spatial velocity driven by $\llambda$. The derivatives of $\llambda\T \FD({\rm model},\q,\qd,\btau)$ follow from those of $\ID$ via $\mmu = \H^{-1}(\q)\,\llambda$ (Section~\ref{sec:fd_so}).

\newcommand{\be}{\begin{equation}}
\newcommand{\ee}{\end{equation}}
\renewcommand{\crm}[1]{(#1 \times)}
\newcommand{\stimes}{\times^*}
\renewcommand{\crf}[1]{(#1 \stimes)}
\renewcommand{\otimes}{\,\overline{\!\times\!}\,^*}
\newcommand{\icrf}[1]{(#1 \otimes)}
\newcommand{\BlkDiag}{{\rm BlkDiag}}
\newcommand{\Sum}{\mathsf{\Sigma}}

\newcommand{\gradq}{\nabla_{\q}}
\newcommand{\grad}{\nabla}

\newcommand{\Sumt}{\overline{\Sum}}
\newcommand{\SumtT}{\Sumt{}\T}

\renewcommand{\red}[1]{{\color{red}#1}}
\renewcommand{\purple}[1]{{\color{purple}#1}}
\newcommand{\linktodo}[1]{\red{[?]}}%

\newcommand{\Om}{\Omega}

\renewcommand{\gS}{\mathsf{S}}

\newcommand{\gPsi}{\mathsf{\Psi}}
\newcommand{\gPsid}{\dot{\gPsi}}
\newcommand{\gPsidd}{\ddot{\gPsi}}

\newcommand*\circled[1]{\tikz[baseline=(char.base)]{
            \node[shape=circle,draw,inner sep=2pt] (char) {\small #1};}}

\newcommand{\colored}[2]{{\color{#1}#2}}
\newcommand{\colornumber}[3]{ \colored{#2}{ #3}}
\renewcommand{\blue}[1]{{\color{blue}#1}}

\newcommand{\bv}{\mathbf{v}}

\section{Global Factorization of the RNEA}
\label{sec:global}
To simplify the analysis, we work with a system-level factorization of the inverse dynamics, in the spirit of the spatial operator algebra of~\cite{JainRodriguez93}. Our presentation follows the version of this factorization developed in~\cite{volpi2026adapting}, which used it to obtain first-order
derivatives for constraint-embedding closed-chain models with configuration-dependent motion subspaces. Here, we summarize only the key definitions and results needed for the developments that follow, specialized to the case of this paper wherein $\mathring{\S}_i = \mathbf{0}$.

\subsubsection{Stacked quantities} Collecting the joint motion subspaces, joint velocities, and body velocities (each in body coordinates), we define
\be
\gS \triangleq \BlkDiag(\S_1, \ldots, \S_N), \quad \gv \triangleq \gS\,\qd, \quad \gV \triangleq \Sum\,\gv = \Sum\,\gS\,\qd
\ee
where $\gV = [\bv_1\T, \ldots, \bv_N\T]\T$, and the sum operator $\Sum$ is a block lower-triangular matrix (in a regular numbering) whose $(i,j)$ block is ${}^i\X_j$ if $j \preceq i$ and zero otherwise. For example, a tree with predecessor array $p = [0,1,2,1]$ gives
\[
\Sum = \begin{bmatrix} \bone & 0 & 0 & 0 \\ {}^2 \X_1 & \bone & 0 &0 \\ {}^3 \X_1 & {}^3 \X_2 & \bone & 0 \\ {}^4 \X_1 & 0 & 0 & \bone  \end{bmatrix}.
\]
Since its diagonal blocks are identities, we define $\Sumt \triangleq \Sum - \eye$, so that, e.g., $\gV_p \triangleq \Sumt\,\gv$ stacks the predecessor velocities ${}^i\bv_{p(i)}$. Cross-product operators of stacked quantities are block diagonal, e.g., $\crm{\gV} = \BlkDiag(\crm{\bv_1}, \ldots, \crm{\bv_N})$, with $\crf{\gV}$ and $\icrf{\gF}$ defined analogously. Similarly, $\gI \triangleq \BlkDiag(\I_1,\ldots,\I_N)$.

\subsubsection{Factorized inverse dynamics} With these definitions, the body accelerations, net body forces, joint forces, and joint torques are given by \cite{JainRodriguez93,volpi2026adapting}
\begin{align}
\gA &= \Sum \left( \gS\,\qdd + \crm{\gV}\,\gv \right) = \Sum\,\gS\,\qdd - \Sum\,\crm{\gv}\,\gV \\
\gf &= \gI\,\gA + \crf{\gV}\,\gI\,\gV \\
\gF &= \Sum\T \gf \\
\btau &= \gS\T \gF = \gS\T \Sum\T \left[ \gI\,\Sum\,\gS\,\qdd + \crf{\gV}\,\gI\,\gV - \gI\,\Sum\,\crm{\gv}\,\gV \right] \label{eq:ID_global}
\end{align}
where $\gF$ stacks the spatial forces transmitted across each joint (i.e., the subtree sums of the net body forces). In \eqref{eq:ID_global}, $\gV$ and $\Sum$ are the only configuration-dependent quantities.

Since ${}^i\dot{\X}_j = -\crm{\bv_i}\,{}^i\X_j + {}^i\X_j\,\crm{\bv_j}$, it follows that
\be
\dot{\Sum} = -\crm{\gV}\,\Sum + \Sum\,\crm{\gV}.
\label{eq:SumDot}
\ee
This is the main tool used in \cite{volpi2026adapting} to derive all quantities below. 

\section{First-Order Derivatives}
\label{sec:FO}
This section summarizes the first-order derivatives of \eqref{eq:ID_global}, specialized from \cite{volpi2026adapting} to the joints considered here.

\subsection{Derivatives on the Configuration Manifold}
Since $\q$ evolves on a manifold $\mathcal{Q}$ and $\qd$ is not, in general, its time derivative, we follow \cite{Singh22} in defining derivatives with respect to $\q$. For example, a spherical joint has an $SO(3)$ configuration that may be stored as a unit quaternion (4 numbers) or a rotation matrix (9 numbers), while its velocity $\bqd_i \in \R^3$ is an angular velocity. In general, each component $\dot{q}_{ij}$ of $\bqd_i$ (for $j = 1,\ldots,n_i$, the DoFs of joint $i$) moves $\bq_i$ along a vector field $X_{ij}(\bq_i)$. For the spherical joint, $X_{ij}$ gives the rate of change of the stored orientation (e.g., quaternion rates) for a unit rotation about the $j$-th body axis. For a function $\vf : \mathcal{Q} \rightarrow \R^m$, we define
\be
\frac{\partial \vf}{\partial \bq_i} \triangleq \begin{bmatrix} \mathcal{L}_{X_{i1}} \vf & \cdots & \mathcal{L}_{X_{in_i}} \vf \end{bmatrix} \in \R^{m\times n_i}
\label{eq:lie_derivs}
\ee
as a matrix of Lie derivatives \cite[Ch.~7]{murray1994mathematical}. Intuitively, column $j$ is the rate of change of $\vf$ when the joint moves with unit velocity $\dot{q}_{ij}$. These derivatives have $n_i$ columns regardless of how $\bq_i$ is stored (e.g., quaternion vs.~rotation matrix), and they reduce to ordinary partial derivatives for revolute and prismatic joints. Equivalently, $\partial \vf / \partial \bq_i$ is the coefficient of $\bqd_i$ in $\frac{{\rm d}}{{\rm d}t}\vf(\q)$:
\be
\frac{\partial \vf }{\partial \bq_i} = \frac{\partial}{\partial \bqd_i}\left[ \frac{{\rm d}}{{\rm d} t} \vf(\q) \right].
\label{eq:lie_derivs_dt}
\ee
Stacking over joints gives $\gradq \vf \triangleq \partial \vf / \partial \q$, and second derivatives (e.g., $\HessD{\llambda\T\btau}{\q}$) apply \eqref{eq:lie_derivs} twice \cite{Singh22,Singh2024}.

\subsection{Building Blocks}
For any fixed vector $\gY$, the following hold \cite{JainRodriguez93}:
\begin{align}
\Sum (\gY \times) \Sum &=  ( \Sum \gY \times) \Sum - \Sum (\Sumt \gY \times) \tag{I.1} \label{eq:I1}\\[.4ex]
\Sum\T \icrf{\gY} \Sum &= \icrf{ \Sum\T \gY } \Sum + \Sumt{}\T \icrf{\Sum\T \gY} \tag{I.2} \label{eq:I2}\\[.4ex]
\Sum\T \gI \Sum &= \Sum\T \gIC + \gIC \Sum - \gIC \tag{I.3} \label{eq:I3}
\end{align}
where $\gIC$ is the block diagonal matrix of composite inertias $\MC_i = \sum_{k\succeq i} {}^k \X_i\T \M_k {}^k \X_i $. Applying \eqref{eq:lie_derivs_dt} with \eqref{eq:SumDot}, and then simplifying with \eqref{eq:I1} and \eqref{eq:I2}, gives the derivatives of $\Sum$ acting on a fixed motion or force vector $\gY$ \cite{volpi2026adapting}:
\begin{align}
\gradq \Sum \gY &= \Sum ( \Sumt \gY \times) \gS \label{eq:SumIdentity} \\
\gradq \Sum\T \gY &= \SumtT \icrf{\Sum\T \gY} \gS \label{eq:SumT_identity}
\end{align}
All results below follow from \eqref{eq:SumIdentity}--\eqref{eq:SumT_identity} together with the identities (I.1)--(I.3).

\subsection{Derivatives of Motion Vectors \cite{volpi2026adapting}}
Let  $\gA_p \triangleq \Sumt(\gS\,\qdd + \crm{\gV}\gv)$ stack the predecessor accelerations ${}^i\a_{p(i)}$ of each body, analogous to $\gV_p$ for velocities. We define the stacked block-diagonal quantities
\begin{align}
\gPsid &\triangleq \crm{\gV_p}\, \gS \label{eq:Psid}\\
\gPsidd &\triangleq \crm{\gA_p}\, \gS + \crm{\gV_p}\, \gPsid \label{eq:Psidd}\\
\gUpd &\triangleq \crm{\gV}\, \gS  + \crm{\gV_p}\, \gS \label{eq:Upd}
\end{align}
whose $i$-th blocks are $\Ppsid_i = \crm{\v_{p(i)}}\S_i$, $\Ppsidd_i = \crm{\a_{p(i)}}\S_i + \crm{\v_{p(i)}}\Ppsid_i$, and $\Uupd_i = \crm{\v_i}\S_i + \Ppsid_i$. The velocity and acceleration derivatives are then \cite{volpi2026adapting}
\begin{align}
\gradq \gV &= \Sum \gPsid, & \grad_\qd \gV &= \Sum \gS, \\
\gradq \gA &= \Sum \gPsidd - \crm{\gV} \Sum \gPsid, & \grad_\qd \gA &=  \Sum \gUpd - \crm{\gV} \Sum \gS.
\end{align}
The block structure of $\Sum$ makes these sparse: when $j \preceq i$, $\frac{\partial \v_i}{\partial \bq_j} = {}^i\X_j \Ppsid_j$, and the derivative is zero otherwise.

\subsection{Derivatives of Forces and Torques \cite{volpi2026adapting}}
A term that repeatedly appears is
\[
\gB(\gI,\gV) \triangleq \crf{\gV}\gI + \icrf{\gI \gV} - \gI \crm{\gV}
\]
which provides $\gf = \gI \gA + \frac{1}{2}\gB \gV$. With $\B_i$ the diagonal blocks of $\gB$, we let $\gBC$ denote the block diagonal matrix of composite quantities $\BC_i = \sum_{k\succeq i} {}^k \X_i\T \B_k {}^k \X_i$ (computed by summing over subtrees, as with $\gIC$). The body and joint force derivatives are
\begin{align}
\grad_\q \gf &= \gI \Sum \gPsidd + \gB \Sum \gPsid, \quad~
\grad_\qd \gf = \gI \Sum \gUpd + \gB \Sum \gS \\
\grad_\q   \gF &= \SumtT \icrf{\gF} \gS  + \Sum\T \gB \Sum \gPsid + \Sum\T \gI \Sum \gPsidd \\
\grad_\qd \gF &= \Sum\T \gI \Sum \gUpd + \Sum\T \gB \Sum \gS
\end{align}
where the extra term in $\grad_\q \gF$ follows from \eqref{eq:SumT_identity}. Finally, since $\btau = \gS\T \gF$, applying identity~\eqref{eq:I3} gives \cite{volpi2026adapting}
\begin{align} \label{eq:fo_q}
\grad_\q \btau &= \gS\T \SumtT \icrf{\gF} \gS + \gS\T \Sum\T \gB \Sum \gPsid + \gS\T \Sum\T \gI \Sum \gPsidd \\
             &= \gS\T \SumtT (\gF \otimes \gS + \gBC \gPsid + \gIC \gPsidd) \nonumber \\&~~~+ (\gIC \gS)\T \Sum \gPsidd + (\gBC\T \gS )\T \Sum \gPsid \nonumber\\[1.5ex]
\grad_\qd \btau &= \gS\T \Sum\T \gI \Sum \gUpd + \gS\T \Sum\T \gB \Sum \gS \label{eq:fo_qd}\\ 
            &= \gS\T \SumtT ( \gIC \gUpd + \gBC \gS)  + (\gIC \gS )\T \Sum \gUpd  + ( \gBC\T \gS )\T \Sum \gS  \nonumber        
\end{align}
Identity~\eqref{eq:I3} splits the result into strict upper-triangle terms with $\SumtT$ and lower-triangle terms with $\Sum$. Algorithm~\ref{alg:tau_FO_v2} gives the resulting pseudocode, matching \cite{Singh22}, with further comparison to prior methods therein. %

\begin{algorithm}[t]
\setstretch{1.15}

\small
\caption{Algorithm For First-Order Derivatives of $\ID$}
\begin{algorithmic}[1]  %
\REQUIRE $ \q, \,\qd ,\, \qdd,\, {\rm model}$

\STATE $ \v_0 = 0; \, \a_{{0}} = -\a_g  $

\FOR{$i=1$ to $N$}

\STATE  $ \v_i =  \v_\p{i} +  \S_i \bqd_i$

\STATE $\a_i =  \a_\p{i} +  \S_i \ddot{\bq}_i + \v_i \times \S_i \bqd_i$ \\

\STATE $\Ppsid_i  =  \v_\p{i}\times \S_i  $\\[.5ex] 
\STATE $\Ppsidd_i  =  \a_\p{i}\times \S_i + \v_\p{i}\times \Ppsid_i   $ \\[.5ex]
\STATE $ \Uupd_i  =  \v_i \times \S_i + \Ppsid_i  $\\[.5ex]

\STATE $\IC_i = \I_i$
\STATE $ \BC_i = [ ( \v_i \times^*) \I_i -  \I_i  ( \v_i \times ) + (\I_i \v_i )\crff ]  $\\[.5ex]

\STATE $ \F_i =  \I_i  \a_i + ( \v_i \times^*) \I_i \v_i  $\\[.5ex]  %

\ENDFOR

\FOR{$i=N$ to $1$}

\STATE $ \tmp{1}{i} = \IC_i  \S_i $\\[.5ex] %

\STATE $\tmp{2}{i} = \BC_i \S_i + \IC_i \Uupd_i $\\[.5ex] %

 \STATE $\tmp{3}{i} = \BC_i  \Ppsid_i + \IC_i \Ppsidd_i  + \F_i \crff \S_i  $\\[.5ex]
\STATE $\tmp{4}{i} =   \BCT{i} \S_i$\\[.5ex] %

\STATE $\Jac{\btau}{\q}[i , \stb{i}] = \S_i\T \tmp{3}{\stb{i}}$ \\[1ex]

\STATE $\Jac{\btau}{\qd}[i , \stb{i}] = \S_i\T \tmp{2}{\stb{i}}$ \\[1ex]

\STATE $\Jac{\btau}{\q}[\st{i}, i] =\tmp{4}{\st{i}}\T \Ppsid_i +  \tmp{1}{\st{i}}\T \Ppsidd_i $ \\[1ex]

\STATE $\Jac{\btau}{\qd}[\st{i}, i] = \tmp{4}{\st{i}}\T \S_i + \tmp{1}{\st{i}}\T \Uupd_i $ \\[1ex]

    \IF {$\p{i} > 0$}
    
        \STATE $\IC_\p{i} \pluseq  \IC_i$
        \STATE $\BC_\p{i} \pluseq  \BC_i $
        \STATE $ \F_\p{i} \pluseq \F_i $ 

    \ENDIF

\ENDFOR
\RETURN $\frac{\partial \btau }{\partial{\q}},\frac{\partial \btau }{\partial{\qd}}$

\end{algorithmic}

\label{alg:tau_FO_v2}
\end{algorithm}

\section{Second-Order Derivatives}
\label{sec:SO}

We now consider the second-order derivatives for $\llambda\T \btau$. Considering \eqref{eq:fo_q}, we have:
\begin{align}
\nonumber
\grad_\q \llambda\T \btau &= \llambda\T \gS\T [ \SumtT \icrf{\gF} \gS + \Sum\T \gB \Sum \gPsid + \Sum\T \gM \Sum \gPsidd]
\end{align}
Then, letting $\gW = \Sum \gS \llambda$, and $\gW_p = \Sumt \gS \llambda$, we have:
\begin{align}
\grad_\q \llambda\T \btau &= \gW_p\T \icrf{\gF} \gS + \gW\T (\gB \Sum \gPsid + \gM \Sum \gPsidd )
\end{align}
Toward further simplifying this expression, we define:
\[
\gH = \Sum\T \gM \gW \quad \gZ = \Sum\T \gB\T \gW \quad \gOmega = \gW_p \times \gS
\]
Using the triple-product identity $\pv_1\T \icrf{\gf} \pv_2 = (\pv_1 \times \pv_2)\T \gf   $ gives:
\begin{equation}
\grad_\q \llambda\T \btau = \gF\T \gOmega  + \gZ\T \gPsid + \gH\T \gPsidd
\label{eq:modtau_dq}
\end{equation}
Likewise, using these definitions with \eqref{eq:fo_qd} gives:
\begin{equation}
\grad_\qd \llambda\T \btau = \gH\T \gUpd + \gZ\T \gS
\label{eq:modtau_dqd}
\end{equation}
Using the form of the mass matrix $\H = \gS\T \Sum\T \gM \Sum \gS$, we also have
\begin{equation}
\grad_\qdd \llambda\T \btau = \gH\T \gS
\label{eq:modtau_dqdd}
\end{equation}
Note that in each term of the sum we have a vector times a matrix, so to obtain second order derivatives, we will need subsequent partials of each vector term individually, and partials of each matrix/vector product when holding the vector fixed.

The rest of the derivation proceeds to follow this approach via the same methodologies and identities, with details given in the appendix. In support of the final form of the equations, for any matrix (e.g., $\gS$) and any vector $\gy$, we denote by:
\[
\gS_\gy = \icrf{\gy}  \gS
\]
Likewise, we can write $
\gB\T \gW = \gD\T \gV$ 
where the matrix $\gD$ takes the same form as $\gB$ modulo a sign:
\[
\gD = - \left[ \crf{\gW} \gM + \icrf{\gM \gW} - \gM \crm{\gW} \right]
 \]

\newcommand{\colora}{red}
\newcommand{\colorb}{OliveGreen}
\newcommand{\colorc}{blue}
\newcommand{\colord}{YellowOrange}
\newcommand{\colore}{Plum}
\newcommand{\colorf}{Mahogany}
\newcommand{\colorg}{Magenta}

The second derivatives are then given via:
\begin{align}
\grad_{\qd \qd} \llambda\T \btau %
             &= (\colored{\colore}{\gDC \gS} )\T \Sumt \gS  + \gS_{\gH}\T (2 \Sum - \eye)\gS  + \gS\T \Sum\T ( \colornumber{5}{\colore}{\gDC\T \gS}) \nonumber \\
             & = \gS\T \Sum\T \colored{\colore}{\gt_5} + \gS_{\gH}\T \gS + {\rm Block~Lower~Triangle} 
\end{align}
where, similar to before, we can use the sparsity of $\Sum$ to get:
\[
\Hess{\llambda\!\T\!\btau}{\bqd_i}{\bqd_j} = \S_i\T \tmp{5}{j}
\]
when $i\prec j$, and 
\[
\Hess{\llambda\!\T\!\btau}{\bqd_i}{\bqd_i} = \S_i\T \tmp{5}{i} + (\h_i \crff \S_i)\T\S_i
\]
The block lower-triangle of this Hessian $\grad_{\qd \qd} \llambda\T \btau$ is symmetric to the block upper triangle.

For the mixed partials we have:
\begin{align}
\grad_{\q \qd} \llambda\T \btau 
			  & = \gOmega\T \Sum\T ( \colored{\colorb}{\gBC \gS + \gMC \gUpd}) + \gPsid{}\T \Sum\T ( \colored{\colore}{\gDC\T \gS} ) \nonumber \\
			  & ~~~+ ( \colornumber{6}{\colorf}{\gS_{\gZ} + \gDC \gPsid + \gBC\T \Om + 2 \gPsid_{\gH}})\T \Sumt \gS  \nonumber \\&~~~ + (\colornumber{7}{\colorg}{\gMC \gOmega + \gS_{\gH}})\T \Sumt \gUpd \nonumber \\
			  &= \gOmega\T \Sum\T \colored{\colorb}{\gt_2} + \gPsid{}\T \Sum\T \colored{\colore}{\gt_5} + \colored{\colorf}{\gt_6\T} \Sumt \gS + \colored{\colorg}{\gt_7\T} \Sumt \gUpd
\end{align}
which gives:
\[
\Hess{\llambda\!\T\!\btau}{\bq_i}{\bqd_j} = \Oomega_i\T \tmp{2}{j} + \Ppsid_i\T \tmp{5}{j} \quad (j\succeq i)
\]
\[
\Hess{\llambda\!\T\!\btau}{\bq_j}{\bqd_i} = \tmp{6}{j}\T \S_i + \tmp{7}{j}\T \Uupd_i \quad (j\succ i)
\]

Considering the second-order Lie derivatives, we have:
\begin{align}
\grad_{\q\q} \llambda\T \btau & = (\colored{\colorc}{\gS_{\gF} + \gBC \gPsid + \gMC \gPsidd})\T \Sum \gOmega \nonumber \\ &~~~+ ( \colored{\colorf}{\gBC\T \gOmega + \gS_{\gZ} + \gDC \gPsid + 2 \gPsid_{\gH}})\T \Sum \gPsid \nonumber \\ &~~~+(\colored{\colorg}{\gMC \gOmega + \gS_{\gH}})\T \Sum \gPsidd + {\rm Upper~Triangle} \nonumber \\
&= \colored{\colorc}{\gt_3\T} \Sum \gOmega + \colored{\colorf}{\gt_6\T} \Sum \gPsid + \colored{\colorg}{\gt_7\T} \Sum \gPsidd + {\rm Upper~Triangle} 
\end{align}
which gives
\[
\Hess{\llambda\!\T\!\btau}{\bq_j}{\bq_i} = \tmp{3}{j}\T \Oomega_i + \tmp{6}{j}\T \Ppsid_i + \tmp{7}{j}\T \Ppsidd_i \quad (j \succeq i)
\]
with the upper triangle given symmetrically.

Finally, since $\grad_\qdd \llambda\T \btau = \gH\T \gS = (\H \llambda)\T$ depends only on $\q$, the only nonzero second-order partial involving $\qdd$ is the mixed partial with $\q$:
\begin{align}
\grad_{\q \qdd} \llambda\T \btau &= \gOmega\T \Sum\T (\colored{\colora}{\gMC \gS}) + (\colored{\colorg}{\gMC \gOmega + \gS_{\gH}})\T \Sumt \gS \nonumber \\
&= \gOmega\T \Sum\T \colored{\colora}{\gt_1} + \colored{\colorg}{\gt_7\T} \Sumt \gS
\end{align}
which gives
\[
\Hess{\llambda\!\T\!\btau}{\bq_i}{\bqdd_j} = \Oomega_i\T \tmp{1}{j} \quad (j \succeq i)
\]
\[
\Hess{\llambda\!\T\!\btau}{\bq_j}{\bqdd_i} = \tmp{7}{j}\T \S_i \quad (j \succ i)
\]

The pseudocode for these operations is given in Algorithm \ref{alg:SO}. We provide an open-source {\sc Matlab} implementation within spatial\_v2\_extended~\cite{spatialv2ext} (\href{https://github.com/ROAM-Lab-ND/spatial_v2_extended/blob/23abec6e6157b3f6f46bbd884296696b79deac10/v3/derivatives/modID_second_derivatives.m}{link}).

\begin{algorithm}[t]

\setstretch{1.15}

\small
\caption{Algorithm For Second-Order Derivatives of $\llambda\T \ID({\rm model}, \q,\qd,\qdd)$}
\label{alg:SO}
\begin{algorithmic}[1]  %
\REQUIRE $ \q, \,\qd ,\, \qdd,\, \llambda,\, {\rm model}$

\STATE $ \v_0 = 0; \, \w_0 = 0; \, \a_{{0}} = -\a_g  $

\FOR{$i=1$ to $N$}

\STATE Run Lines 3-10 of Algorithm 1 %

\STATE  $ \w_i =  \w_\p{i} +  \S_i \llambda_i$

\STATE $\Oomega_i = \w_\p{i}\times \S_i$ 

\STATE $ \DC_i = -[ ( \w_i \times^*) \I_i -  \I_i  ( \w_i \times ) + (\I_i \w_i )\crff ] $ 

\STATE $ \h_i =  \I_i  \w_i $   %

\STATE $ \z_i =  \BCT{i} \w_i $\\[.5ex]  %

\ENDFOR

\FOR{$i=N$ to $1$}

\STATE Run Lines 13-20 of Algorithm 1 \\[.5ex]

\STATE $\tmp{5}{i} =   \DCT{i} \S_i$\\[.5ex] %

\STATE $\tmp{6}{i} =   \DC_i \Ppsid_i + \BCT{i} \Oomega_i + 2 \h_i \crff \Ppsid_i + \z_i\crff\S_i$\\[.5ex] %

\STATE $\tmp{7}{i} =   \IC_i \Oomega_i + \h_i \crff \S_i$\\[.5ex] %

\STATE $\Jac{\llambda\!\T\!\btau}{\bq_i} = \F_i\T \Oomega_i + \z_i\T \Ppsid_i + \h_i\T \Ppsidd_i$ \\[1ex]

\STATE $\Jac{\llambda\!\T\!\btau}{\bqd_i} = \h_i\T \Uupd_i + \z_i\T \S_i$ \\[1ex]

\STATE $\HessD{\llambda\!\T\!\btau}{\qd}[i,\st{i}] = \S_i\T \tmp{5}{\st{i}}$ \\[1ex]

\STATE $\Hess{\llambda\!\T\!\btau}{\q}{\qd}[i,\st{i}] = \Oomega_i\T \tmp{2}{\st{i}} + \Ppsid_i\T \tmp{5}{\st{i}}$ \\[1ex]

\STATE $\HessD{\llambda\!\T\!\btau}{\q}[\st{i},i] = \tmp{3}{\st{i}}\T \Oomega_i + \tmp{6}{\st{i}}\T \Ppsid_i + \tmp{7}{\st{i}}\T \Ppsidd_i$ \\[1ex]

\STATE $\Hess{\llambda\!\T\!\btau}{\q}{\qd}[\stb{i},i] = \tmp{6}{\stb{i}}\T \S_i + \tmp{7}{\stb{i}}\T \Uupd_i$ \\[1ex]

\STATE $\Hess{\llambda\!\T\!\btau}{\q}{\qdd}[i,\st{i}] = \Oomega_i\T \tmp{1}{\st{i}}$ \\[1ex]

\STATE $\Hess{\llambda\!\T\!\btau}{\q}{\qdd}[\stb{i},i] = \tmp{7}{\stb{i}}\T \S_i$ \\[1ex]

\STATE $\HessD{\llambda\!\T\!\btau}{\qd}[i,i] \pluseq ( \h_i \crff \S_i)\T \S_i $ \\[1ex]

    \IF {$\p{i} > 0$}
        \STATE Run Lines 22-24 of Algorithm 1
        \STATE $\DC_\p{i} \pluseq \DC_i $ \\[.5ex]
        \STATE $ \h_\p{i} \pluseq \h_i $ \\[.5ex]
        \STATE $ \z_\p{i} \pluseq \z_i $ \\[.5ex]
    \ENDIF

\ENDFOR
\RETURN $\frac{\partial \btau }{\partial{\q}},\frac{\partial \btau }{\partial{\qd}}$, $\frac{\partial \llambda\!\T\!\btau }{\partial{\q}},\frac{\partial \llambda\!\T\!\btau }{\partial{\qd}}$, $\HessD{\llambda\!\T\!\btau}{\q}$, $\HessD{\llambda\!\T\!\btau}{\qd}$, $\Hess{\llambda\!\T\!\btau}{\q}{\qd}$, $\Hess{\llambda\!\T\!\btau}{\q}{\qdd}$

\end{algorithmic}

\end{algorithm}

\section{Contracted Second-Order Partials of Forward Dynamics}
\label{sec:fd_so}

This section briefly recaps the main theoretical results of \cite{nganga2021accelerating}, which cover how this algorithm can also be used to compute directional second-order derivatives of the forward dynamics:
\begin{align}
    \qdd &= \H^{-1}(\q)\left( \btau -  \C(\q,\qd)\qd - \g(\q) \right)
    \label{fwd_dyn2} \\
    &= \FD({\rm model},\q, \qd, \btau)
    \label{for_dyn_model}
\end{align}
At first order, $\partial \FD/ \partial \mathbf{x} = -\H^{-1} \partial \ID / \partial \mathbf{x}$ for $\mathbf{x} \in \{\q, \qd\}$ and $\partial \FD / \partial \btau = \H^{-1}$ \cite{nganga2021accelerating}. Contracting with $\llambda$ and letting $\mmu = \H^{-1} \llambda$ gives
\begin{align}
\Jac{\llambda\T\! \FD}{\{\q,\qd\}} = -\Jac{\,\mmu\T\! \ID}{\{\q,\qd\}}, \quad
\Jac{\llambda\T\! \FD}{\btau} = \mmu\T 
\label{eq:modID_FO_CR}
\end{align}
Here $\mmu$ is obtained in $O(N)$ by one call to the ABA with $\llambda$ in place of $\btau$ and with gravity and joint velocities set to zero. The partials of $\mmu\T \ID$ are first-order outputs of Algorithm~\ref{alg:SO} with $\mmu$ in place of $\llambda$. This yields the directional first-order partials of $\FD$ in $O(N)$ without forming $\H^{-1}$.

At second order, evaluating all partials of $\ID$ at $\qdd = \FD({\rm model},\q,\qd,\btau)$, we can compute:
\begin{align}
\HessD{\llambda\T\! \FD}{\q} = -\HessD{\,\mmu\T\! \ID}{\q} + \mathbf{A} + \mathbf{A}\T
\label{eq:qq_CR}
\end{align}
where 
\begin{align}
\mathbf{A} &= - \mathbf{N}\T \grad_\q \big(\H(\q) \mmu\big) \\&= - \mathbf{N}\T \Hess{\mmu\T \! \ID}{\qdd}{\q} \label{eq:chain_matrix_prod}\\
\mathbf{N} &= -\H^{-1} \Jac{\ID}{\q} = \Jac{\FD}{\q}
\end{align}
The quantity $-\HessD{\,\mmu\T\! \ID}{\q}$ can be computed directly by Algorithm~\ref{alg:SO} (in time $O(Nd)$). In $\mathbf{A}$, $\mathbf{N}$ gives the first-order derivative of forward dynamics w.r.t. $\q$, while $\grad_\q \H(\q) \mmu$ can also be recognized as the transpose of an output of Algorithm~\ref{alg:SO}. While the product in $\mathbf{A}$ could be computed using $n$ calls to contracted ID as in \cite{nganga2021accelerating}, assembling this term via a matrix-matrix product was found more efficient herein for the cases with $n\le50$ as considered. 

Unlike \cite{nganga2021accelerating}, \eqref{eq:qq_CR} keeps $\HessD{\,\mmu\T\! \ID}{\q}$ outside $\mathbf{A}$, where it would be symmetrized. That is harmless for the single-DoF joints of \cite{nganga2021accelerating}, but here Lie derivatives need not commute, so this Hessian is generally not symmetric. 

The remaining partials follow in the same way \cite{nganga2021accelerating}:
\begin{align}
\HessD{\llambda\T\! \FD}{\qd} &= -\HessD{\,\mmu\T\! \ID}{\qd} \\
\Hess{\llambda\T\! \FD}{\q}{\qd} &= -\Hess{\,\mmu\T\! \ID}{\q}{\qd} - \Hess{\mmu\T \! \ID}{\q}{\qdd} \Jac{\FD}{\qd} \\
\Hess{\llambda\T\! \FD}{\q}{\btau} &= - \Hess{\mmu\T \! \ID}{\q}{\qdd} \H^{-1}
\end{align}
where $\Hess{\mmu\T \! \ID}{\q}{\qdd}$ is the output of Algorithm~\ref{alg:SO} directly, and the remaining second partials with $\btau$ are zero since $\FD$ is affine in $\btau$. %

\section{Results}

\subsection{Correctness}
The correctness of the algorithm was checked by using the complex-step approximation (on Lie Groups \cite{cossette2020complex}) applied to the $\llambda\T [\Jac{ \btau}{\q} ~ \Jac{\btau}{\qd}]$ with respect to $\q$, $\qd$, and $\qdd$. The complex step gives machine precision derivatives, but at the expense of overhead associated with arithmetic in the complex plane. Code is available online~\cite{spatialv2ext} (\href{https://github.com/ROAM-Lab-ND/spatial_v2_extended/blob/23abec6e6157b3f6f46bbd884296696b79deac10/v3/unit_tests/UnitTest_SecondOrderDerivation.m}{link}), which empirically verifies the algorithm.%

\subsection{C++ Benchmarks}
\label{sec:cpp_bench}
To evaluate performance in a compiled setting, we implemented Algorithm~\ref{alg:SO} and the associated forward dynamics chain-rule within the Pinocchio rigid-body dynamics library~\cite{carpentier2019pinocchio,pinocchioModDerivs} and compared against AD-based alternatives using CasADi~\cite{andersson2019casadi} code generation. All benchmarks were compiled with Clang~14 ({\tt $-$O3, $-$march=native}) and executed on a single core of an Intel Core i5-12400 at a fixed 2.5\,GHz (Turbo Boost disabled). Timing is averaged over $10^5$ iterations. We consider five robot models of increasing complexity: a double pendulum ($n\!=\!2$), UR$_3$ ($n\!=\!6$), HyQ ($n\!=\!18$), ATLAS ($n\!=\!36$), and Talos ($n\!=\!50$).
Table~\ref{tab:cpp_summary} summarizes the complexity of each method and the speedup of Algorithm~\ref{alg:SO} on the largest model.

\begin{table}[t]
\centering
\caption{Complexity of each method and speedup of Algorithm~\ref{alg:SO} on Talos ($n=50$). Methods are named as in Fig.~\ref{fig:time_cpp_id}. The $\FD$ columns use their counterparts in Fig.~\ref{fig:time_cpp_fd}.}
\label{tab:cpp_summary}
\footnotesize\setlength{\tabcolsep}{2pt}
\begin{tabular}{@{}lcccc@{}}
\toprule
 & \multicolumn{2}{c}{$\llambda\T\ID$ (Fig.~\ref{fig:time_cpp_id})} & \multicolumn{2}{c}{$\llambda\T\FD$ (Fig.~\ref{fig:time_cpp_fd})} \\
\cmidrule(lr){2-3}\cmidrule(lr){4-5}
Method & Cost & Speedup & Cost & Speedup \\
\midrule
\textbf{Algorithm~\ref{alg:SO} (proposed)} & $O(Nd)$    & ---    & $O(N^3)^{\dagger}$ & --- \\
$\ID$/$\FD$ SO analytical~\cite{Singh2024}  & $O(Nd^2)$  & 15.7$\times$ & $O(N^4)$ & 60$\times$ \\
Hand-derived FoR($\llambda\T\btau$)          & $O(Nd)$    & 6.2$\times$  & $O(N^3)^{\dagger}$ & 2.1$\times$ \\
CasADi FoR($\llambda\T\btau$)              & $O(Nd)^{*}$ & 6.2$\times$ & $O(N^2)^{*}$ & n/a$^{\ddagger}$ \\
$\AD(\llambda\T\,\text{Alg.~\ref{alg:tau_FO_v2}})$ & $O(N^2d)$  & 34.6$\times$ & $O(N^3)$ & n/a$^{\ddagger}$ \\
$\AD(\partial (\llambda\T \btau) / \partial \mathbf{x})$ & $O(N^2)$  & 10.9$\times$ & $O(N^2)$ & n/a$^{\ddagger}$ \\
\bottomrule
\end{tabular}\\[2pt]
{\footnotesize $^{*}$Complexity empirically observed. $^{\dagger}$As implemented, via the dense chain-rule products of Section~\ref{sec:fd_so}. $^{\ddagger}$ Not run for ATLAS and Talos: the projected memory needed to compile the generated code exceeded the capacity of the benchmark machine.}
\vspace{-2ex}
\end{table}

\subsubsection{Inverse Dynamics}
\begin{figure}
    \centering
    \includegraphics[width = \columnwidth]{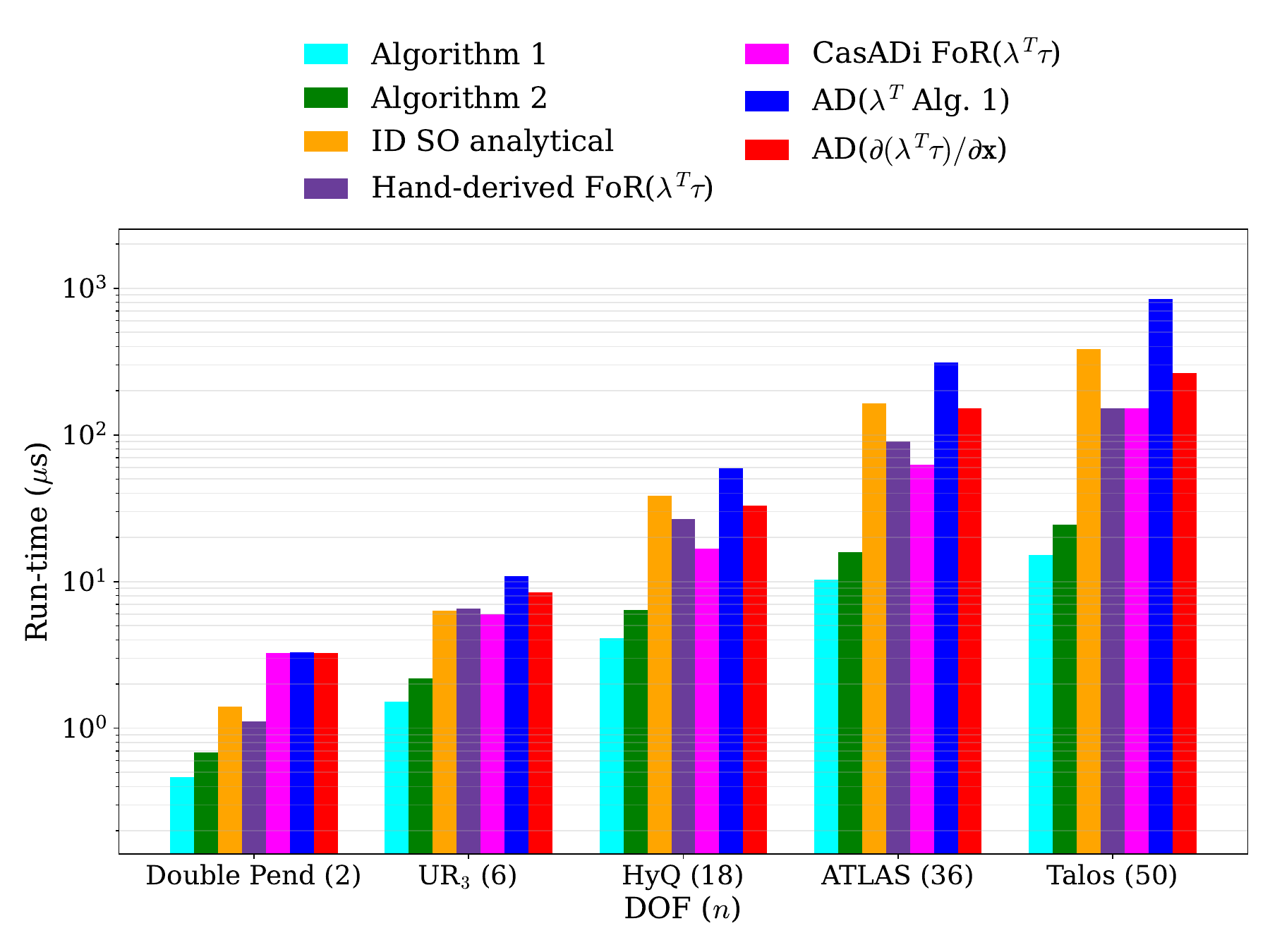}
    \caption{C++ timing comparison for $\llambda\T$ $\ID$ second-order derivatives (Clang, $-$O3).}
    \label{fig:time_cpp_id}
\end{figure}

Fig.~\ref{fig:time_cpp_id} shows the results for $\llambda\T$ $\ID$ second-order derivatives. The methods differ as follows:
\begin{itemize}
    \item \textbf{Algorithm~\ref{alg:tau_FO_v2}}: first-order baseline.
    \item \textbf{Algorithm~\ref{alg:SO}}: computes the $n \times n$ directional Hessians directly, without forming any $n \times n \times n$ tensor.
    \item \textbf{$\ID$ SO analytical}~\cite{Singh2024}: forms the full tensors $\partial^2 \btau / \partial \q^2$, etc. This serves as the full second-order baseline. The timings do not include contraction with $\llambda$.
    \item \textbf{CasADi FoR($\llambda\T\btau$)}: forward-over-reverse AD on the scalar $\llambda\T \btau$ as built from \eqref{eq:modid}. CasADi exploits sparsity, empirically giving $O(Nd)$ for trees.
    \item \textbf{Hand-derived FoR($\llambda\T \btau$)}\footnote{This approach ports a prior {\sc Matlab} implementation from \texttt{spatial\_v2\_extended} (\href{https://github.com/ROAM-Lab-ND/spatial_v2_extended/blob/eb0db66851d67b81bbad3cdbcbb3ed78953c359a/v3/derivatives/modID_second_derivatives.m}{link}) while extending it to address branch-induced sparsity. See \cite{caramizaru2026contracted} for other recent advances on this general approach, including an in-depth comparison with AD and graph-level optimization.}: hand-rolled forward-over-reverse AD that propagates only the tangents that can be nonzero given the branching.
    \item $\AD(\llambda\T \text{\bf Alg.~\ref{alg:tau_FO_v2}})$: Algorithm~\ref{alg:tau_FO_v2} forms the full first-order derivatives $\partial \btau / \partial \q$, which are contracted with $\llambda$. One AD pass is then taken over the contracted result.
    \item $\AD(\partial (\llambda\T \btau) / \partial \mathbf{x})$:  The first-order lines of Algorithm~\ref{alg:SO} compute $\partial (\llambda\T \btau) / \partial \mathbf{x}$ for $\mathbf{x} = \{\q,\qd\}$ in $O(N)$. One AD pass over these then gives all second partials, including those with $\qdd$.
\end{itemize}
Algorithm~\ref{alg:SO} outperforms all second-order alternatives, by $6.2\times$ or more on Talos (Table~\ref{tab:cpp_summary}).

The speedup of Algorithm~\ref{alg:SO} over the full tensor method grows from $2.0\times$ at $n\!=\!2$. The $O(Nd)$ vs.\ $O(Nd^2)$ complexity gap predicts a speedup that grows with the depth of the tree rather than with $n$. The jump from ATLAS to Talos comes mostly from the dense $n \times n \times n$ output tensors of the full method, which our timings clear before every call: clearing alone takes about a quarter of its run time for ATLAS and nearly 40\% for Talos. The speedup over the hand-derived FoR implementation grows from $1.6\times$ at $n\!=\!2$; on HyQ, ATLAS and Talos, our FoR port is $1.4$--$2.5\times$ faster than the full tensor method. Similarly, the AD-over-full-FO approach (blue bar) grows as $O(N^2 d)$ and becomes the slowest method for large models.
\subsubsection{Forward Dynamics}
\begin{figure}
    \centering
    \includegraphics[width = \columnwidth]{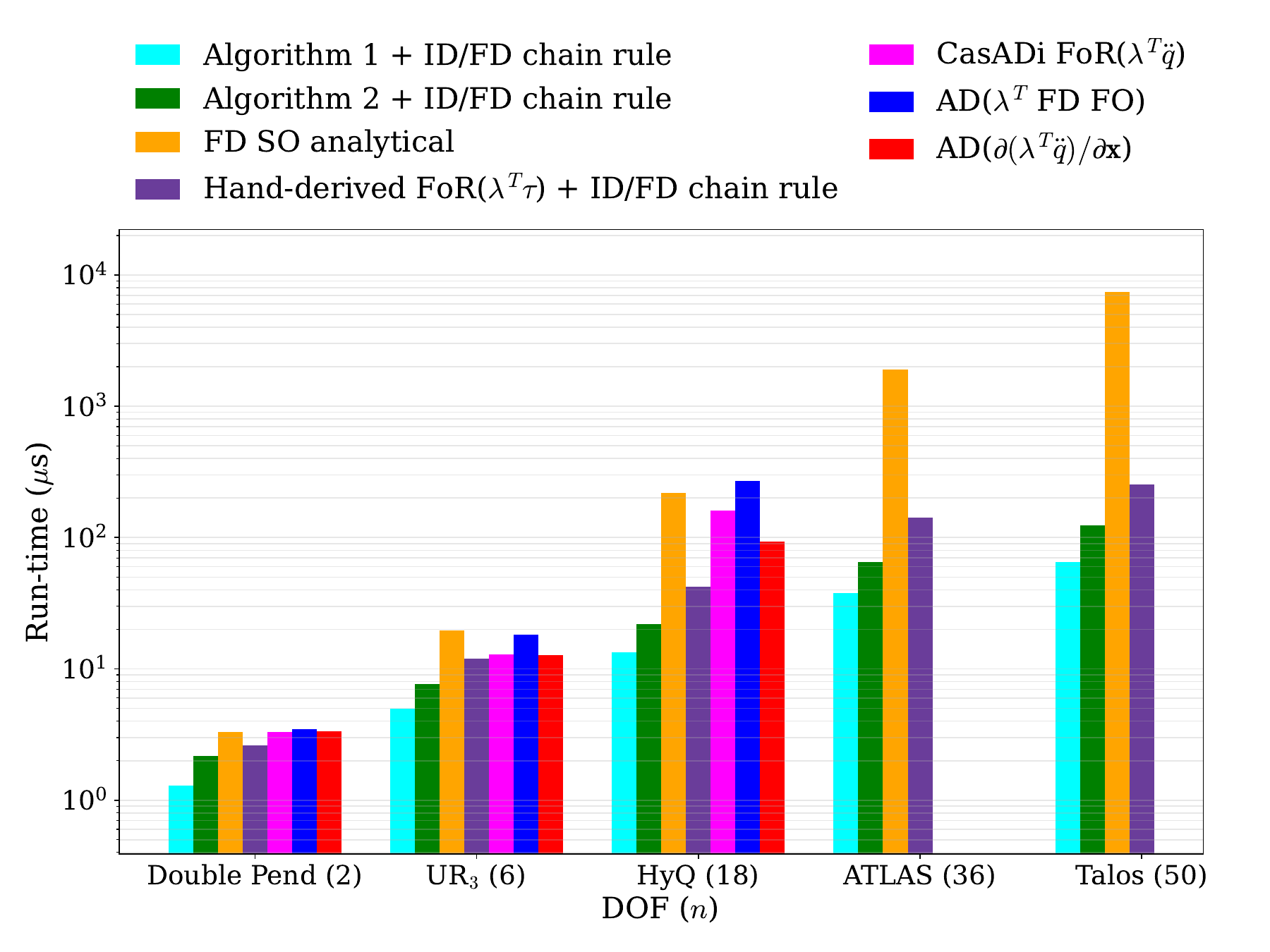}
    \caption{C++ timing comparison for $\llambda\T$ $\FD$ second-order derivatives (Clang, $-$O3).}
    \label{fig:time_cpp_fd}
\end{figure}

Fig.~\ref{fig:time_cpp_fd} shows the analogous comparison for $\llambda\T$ $\FD$ second-order derivatives, computed via the chain-rule expressions in Section~\ref{sec:fd_so}. The analytical methods share the chain rule:
\begin{itemize}
    \item \textbf{Algorithm~\ref{alg:tau_FO_v2} + ID/FD chain rule}: first-order baseline.
    \item \textbf{Algorithm~\ref{alg:SO} + ID/FD chain rule}: (a)~Algorithm~\ref{alg:SO}, in $O(Nd)$; (b)~the ABA and its first-order derivatives, with $\mathbf{N}$ and $\partial \FD / \partial \qd$ formed as dense products with $\H^{-1}$; (c)~the dense products of \eqref{eq:chain_matrix_prod}. Steps~(b) and~(c) are $O(N^3)$ and dominate.
    \item \textbf{$\FD$ SO analytical}~\cite{Singh2024}: the full $\ID$ tensors, mapped by the chain rule to the four full $\FD$ tensors (no contraction with $\llambda$). It is $O(N^4)$ as implemented, since its dense matrix products beat the $O(N^3)$ variant~\cite{Singh2024} at these $n$.
    \item \textbf{Hand-derived FoR($\llambda\T \btau$) + ID/FD chain rule}: the hand-derived FoR replaces step~(a).
    \item \textbf{CasADi FoR($\llambda\T\qdd$)}: forward-over-reverse AD on $\llambda\T \qdd$, with $\qdd$ from the ABA.
    \item $\AD(\llambda\T \text{\bf FD FO})$: $\partial \qdd / \partial \q$ from \cite{Singh22}, contracted with $\llambda$, then one AD pass.
    \item $\AD(\partial (\llambda\T \qdd) / \partial \mathbf{x})$: $\partial (\llambda\T \qdd) / \partial \mathbf{x}$, $\mathbf{x} = \{\q,\qd\}$ as given in $O(N)$ by Section~\ref{sec:fd_so}, then one AD pass, which gives all second partials, including those with $\btau$. 
\end{itemize}
The speedups over the hand-derived FoR (Table~\ref{tab:cpp_summary}) are smaller than for $\ID$ because steps~(b) and~(c) are the same for both methods and take most of the run time for the larger models: about three quarters for HyQ, ATLAS and Talos, comparing with the $\ID$ timings of Fig.~\ref{fig:time_cpp_id}. Note that the CasADi codegen approaches were not run for ATLAS and Talos, since the projected memory needed to compile the generated code exceeded the capacity of the benchmark machine, whereas the analytical method scales without difficulty. For HyQ ($n\!=\!18$), where all approaches succeeded, the proposed method is $9.9\times$ faster than the full tensor method, $1.9\times$ faster than the hand-derived FoR implementation, and $4.2$--$12.2\times$ faster than the AD alternatives.

\section{Conclusions}

This paper has developed a new algorithm for the second-order directional derivatives of the inverse dynamics model. We did so through a global analysis of the equations of motion, and its mapping to efficient computational structures, as pioneered originally by Jain \cite{JainRodriguez93} in the case of first-order derivatives. The resulting algorithm is order $O(Nd)$, while its use to obtain second-order directional derivatives of the forward dynamics algorithm is $O(N^3)$ as implemented. {\sc Matlab} code for the algorithm has been made available open-source~\cite{spatialv2ext} and its correctness has been verified using the complex step method on Lie groups. Benchmarks in C++ (Pinocchio)~\cite{pinocchioModDerivs} show that the algorithm is cheaper than using automatic differentiation, while it is also more general since many AD packages do not natively support computing the sensitivities for functions defined on Lie groups. %

\section*{Acknowledgement}
The authors acknowledge the use of Claude (Anthropic) for assistance on revising original human prose, and on porting original MATLAB versions of our methods to C/C++. All algorithm derivation and initial (MATLAB) implementation was done by people. AI was also used to check the typeset equations against the unit-tested implementations.

\section*{Second-Order Derivation Detail}

\subsection{Building Blocks}
The following can be verified for a fixed vector $\gY$:
\begin{align}
\grad_\q   \gPsid\T \gY &= \gS_\gY\T \Sum \gPsid \\ 
\grad_\q   \gPsidd\T \gY &= \gS_\gY\T \Sum \gPsidd + 2 \gPsid_\gY\T \Sum \gPsid \\ 
\grad_\q   \gOmega\T \gY &= \gS_\gY\T \Sum \gOmega \\
\grad_\qd \gPsid\T \gY  &= \gS_\gY\T \Sumt \gS \\
\grad_\qd \gUpd\T \gY   &= \gS_\gY\T (\Sum + \Sumt) \gS \\
\grad_\qd \gPsidd\T \gY &= \gS_\gY\T \Sumt \gUpd + 2 \gPsid_\gY\T \Sumt \gS
\end{align}
where
\[
\gS_\gY = \gY \crff \gS \quad \gPsid_\gY=\gY \crff \gPsid 
\]
The derivation of these properties relies repeatedly on identity \eqref{eq:I1} in the main text, as well as various properties of spatial cross products (e.g., the triple-product used in the main text). The other one that is needed is a commutator identity stating that for any force vector $\gF$ and motion vector $\gV$
\[
(\gV \times^* \gF) \crff  = (\gV \times^*) \icrf{\gF} - \icrf{\gF} \crf{\gV}
\]

We can consider the derivatives of the new quantities defined in the main text:
\begin{align}
    \grad_\q \gZ &= \gradq \Sum\T \gB\T \Sum \gS \llambda \nonumber\\  &= \SumtT \gS_{\gZ} + \Sum\T \gB\T \Sum \gOmega + \Sum\T \gD\T \Sum \gPsid \\
    \grad_\q \gH &= \gradq \Sum\T \gM \Sum \gS \llambda \nonumber \\&= \SumtT \gS_\gH + \Sum\T \gM \Sum \gOmega \\
    \grad_\qd \gZ &= \grad_{\qd} \Sum\T \gD\T \Sum \gS \qd \nonumber\\&= \Sum\T \gD\T \Sum \gS 
\end{align}

The second derivatives pull together these results:
\begin{align}
    \HessD{\llambda\T\!\btau}{\qd} &= \grad_\qd \gS\T \gZ + \gUpd\T \gH \nonumber \\
                                   &= \gS\T \grad_\qd \gZ + \left. \grad_\qd \gUpd\T \gY \right|_{\gY=\gH} \nonumber \\
                                   &= 
                                   \gS\T \Sum\T \gD\T \Sum \gS + \gS_{\gH}\T (\Sum + \Sumt) \gS
\end{align}
Applying \eqref{eq:I3} to $\Sum\T \gD\T \Sum$, with $\gDC$ the composite of $\gD$ (analogous to $\gIC$ and $\gBC$), and using $\Sum = \eye + \Sumt$ gives
\begin{align}
\HessD{\llambda\T\!\btau}{\qd} = \underbrace{\gS\T \Sum\T (\gDC\T \gS) + \gS_{\gH}\T \gS}_{\rm block~upper~triangle} + \underbrace{(\gDC \gS + 2\gS_{\gH})\T \Sumt \gS}_{\rm strict~lower~triangle}
\end{align}

Likewise for the mixed partials:
\begin{align}
        \Hess{\llambda\T\!\btau}{\q}{\qd} &= \grad_\qd \gOmega\T \gF + \gPsid\T \gZ + \gPsidd\T \gH \nonumber \\
        &= \gOmega\T \grad_\qd \gF + \left. \grad_\qd \gPsid\T \gY \right|_{\gY = \gZ} + \gPsid\T \grad_\qd \gZ + \left. \grad_\qd \gPsidd\T \gY \right|_{\gY = \gH} \nonumber \\
         &= \gOmega\T [\Sum\T \gM \Sum \gUpd + \Sum\T \gB \Sum \gS] +\gS_{\gZ}\T\Sumt \gS \nonumber \\
         &~~~ + \gPsid\T \Sum\T \gD\T \Sum \gS + \gS_{\gH} \T \Sumt \gUpd + 2 \gPsid_{\gH}\T \Sumt \gS
\end{align}
\begin{align}
\Hess{\llambda\T \! \btau}{\qdd}{\q} &= \grad_\q \gH\T\gS = \gS\T \SumtT \gS_{\gH} + \gS\T \Sum \T \gM \Sum \gOmega \\
         &= \gS\T \SumtT (\gS_{\gH} + \gMC \gOmega) + \gS\T \gMC \Sum \gOmega
\end{align}
where the second line uses \eqref{eq:I3}. Its transpose, $\grad_{\q\qdd} \llambda\T \btau$, is the form used in Section~\ref{sec:SO} and Algorithm~\ref{alg:SO}.

Finally for the second derivative w.r.t.~$\q$ we have:
\begin{align}
    \Hess{\llambda\T\!\btau}{\q}{\q} &= \gradq \gOmega\T \gF + \gPsid\T \gZ + \gPsidd\T \gH \nonumber \\ &= \gS_\gF\T \Sum \gOmega + \gOmega\T \gradq \gF + \gS_{\gZ}\T \Sum \gPsid + \gPsid\T \gradq \gZ 
    \nonumber \\&~~~+ \gS_\gH\T \Sum \gPsidd + 2 \gPsid_\gH\T \Sum \gPsid + \gPsidd\T  \gradq \gH \nonumber
\end{align}
which is expanded as
\begin{align}
  \Hess{\llambda\T\!\btau}{\q}{\q} &= \gS_\gF \T \Sum \gOmega + \gOmega\T \SumtT \gS_\gF \nonumber \\
   &~~~+ \gS_\gZ\T \Sum \gPsid + \gPsid\T \SumtT \gS_\gZ \nonumber \\
   &~~~+ \gS_\gH\T \Sum \gPsidd + \gPsidd\T \Sumt\T \gS_\gH \nonumber \\
  &~~~+ \gOmega\T \Sum\T \gB \Sum \gPsid + \gPsid\T \Sum\T \gB\T \Sum \gOmega \nonumber \\
  &~~~+ \gOmega\T \Sum\T \gM \Sum \gPsidd + \gPsidd\T \Sum\T \gM \Sum \gOmega \nonumber \\
   &~~~+ 2 \gPsid_\gH\T \Sum \gPsid + \gPsid\T \Sum\T \gD\T \Sum \gPsid
\end{align}
The process of converting these remaining equations to the lower or upper triangle forms reported in the main text rely upon repeated use of identity \eqref{eq:I3} (similar to the case of the second partials w.r.t. $\qd$ above) to split apart the sandwich terms such as $\Sum\T \gM \Sum$, $\Sum\T \gB \Sum$, and $\Sum\T \gD\T \Sum$.

\bibliographystyle{IEEEtran}
\IfFileExists{arxiv/secondOrder.bib}{\bibliography{arxiv/secondOrder}}{\bibliography{secondOrder}}

\vfill
\pagebreak
\section*{Summary.}
\setcounter{equation}{0}

\let\OrigEq\theequation
\renewcommand\theequation{S.\OrigEq}

\noindent \underline{\bf Definitions:}

\vspace{5px}

\noindent {\em Inverse Dynamics}

\begin{align*}
    \gv &\triangleq \gS \, \qd \\
    \gV &\triangleq \Sum \,  \gS \, \qd \\
    \gA &\triangleq \Sum \, \left( \gS \, \qdd + \crm{\gV}\, \gv \right) \\
    \gf &\triangleq \gI  \gA + \crf{\gV} \gI  \gV \\
    \gF &\triangleq \Sum\T \gf = \Sum\T \left[ \gI\, \gA \,+ \, \crf{\gV} \,\gI \,\gV \,\right] \\
    \btau &\triangleq \gS\T \gF = \gS\T \Sum\T \left[ \gI\, \gA \,+ \, \crf{\gV} \,\gI \,\gV \,\right]
\end{align*}

\noindent {\em First-Order Partials of ID}
\begin{align*}
    \gV_p &\triangleq \Sumt \,  \gS \, \qd \\
    \gA_p &\triangleq \Sumt \, \left( \gS \, \qdd + \crm{\gV}\, \gv \right) \\
    \gPsid &\triangleq \gV_p \times \gS \\
    \gPsidd &\triangleq \crm{\gA_p} \gS + \crm{\gV_p} \gPsid \\
\gUpd &\triangleq \crm{\gV} \gS  + \crm{\gV_p} \gS \\
    \gB &\triangleq  \crf{\gV}\gM + \icrf{\gM \gV} - \gM \crm{\gV}
\end{align*}

\noindent  {\em Second-Order Partials of ID}
\begin{align*}
\gW &\triangleq \Sum \gS \llambda \\
\gH &\triangleq \Sum\T \gM \gW\\
\gZ &\triangleq \Sum\T \gB\T \gW \\
\gOmega &\triangleq \gW_p \times \gS \\
\gD &\triangleq  - \left[ \crf{\gW} \gM + \icrf{\gM \gW} - \gM \crm{\gW} \right]
\end{align*}

\noindent \underline {\bf Identities:}

\vspace{5px}

\noindent  {\em Summation Identities}

\begin{align}
\Sum (\gY \times) \Sum &=  ( \Sum \gY \times) \Sum - \Sum (\Sumt \gY \times) \\
\Sum\T \icrf{\gY} \Sum &= \icrf{ \Sum\T \gY } \Sum + \Sumt{}\T \icrf{\Sum\T \gY} \\
\Sum\T \gI \Sum &= \Sum\T \gIC + \gIC \Sum - \gIC\\
\gradq \Sum \gY &= \Sum ( \Sumt \gY \times) \gS \\
\gradq \Sum\T \gY &= \SumtT \icrf{\Sum\T \gY} \gS
\end{align}

\noindent  {\em Cross Products}

\begin{align}
(\pv_1 \times \pv_2)\T \gf &= -\pv_2\T \icrf{\gf} \pv_1 = (\gf \crff \pv_2)\T \pv_1   \\
\icrf{\gf}\T &= -\icrf{\gf} \\
(\pv \times^* \gf) \crff  &= (\pv \times^*) \icrf{\gf} - \icrf{\gf} \crf{\pv}
\end{align}

\noindent {\em Derivative Identities}
\begin{align}
\grad_\q   \gPsid\T \gY &= \gS_\gY\T \Sum \gPsid \\ 
\grad_\q   \gPsidd\T \gY &= \gS_\gY\T \Sum \gPsidd + 2 \gPsid_\gY\T \Sum \gPsid \\ 
\grad_\q   \gOmega\T \gY &= \gS_\gY\T \Sum \gOmega \\
\grad_\qd \gPsid\T \gY  &= \gS_\gY\T \Sumt \gS \\
\grad_\qd \gUpd\T \gY   &= \gS_\gY\T (\Sum + \Sumt) \gS \\
\grad_\qd \gPsidd\T \gY &= \gS_\gY\T \Sumt \gUpd + 2 \gPsid_\gY\T \Sumt \gS \\
\gS_\gY &\triangleq \gY \crff \gS \nonumber \\
\gPsid_\gY &\triangleq \gY \crff \gPsid  \nonumber
\end{align}

\vfill 
\pagebreak

~\\[-2ex] 

\noindent  \underline{\bf Vector Derivatives} 

\vspace{5px} 

\noindent {\bf \em Note: All derivatives taken in body-coordinates}

\vspace{5px}

\noindent {\em For First-Order Algorithm}
\begin{align}
\gradq \gV &= \Sum \gPsid \\
\gradq \gA &=\Sum \gPsidd - \crm{\gV} \Sum \gPsid \\[1ex] 
\grad_\qd \gV & = \Sum \gS \\
\grad_\qd \gA &=  \Sum \gUpd - \crm{\gV} \Sum \gS \\[1ex]
\grad_\q   \gF &= \SumtT \icrf{\gF} \gS  + \Sum\T \gB \Sum \gPsid + \Sum\T \gM \Sum \gPsidd \\
\grad_\qd \gF &= \Sum\T \gM \Sum \gUpd + \Sum\T \gB \Sum \gS 
\end{align}

\noindent {\em For Second-Order Algorithm}
\begin{align}
    \gradq \gW & = \Sum \gOmega \\
    \grad_\q \gZ &= \SumtT \gS_{\gZ} + \Sum\T \gB\T \Sum \gOmega + \Sum\T \gD\T \Sum \gPsid \\
    \grad_\q \gH &= \SumtT \gS_\gH + \Sum\T \gM \Sum \gOmega \\
    \grad_\qd \gZ &= \Sum\T \gD\T \Sum \gS 
\end{align}

\vspace{5px} 

\noindent  \underline {\bf Final Results}

\vspace{5px}

\noindent {\em First-Order}

\begin{align}
\grad_\q \btau &= \gS\T \SumtT \gS_{\gF} + \gS\T \Sum\T \gB \Sum \gPsid + \gS\T \Sum\T \gM \Sum \gPsidd \\[1.5ex]
\grad_\qd \btau &= \gS\T \Sum\T \gM \Sum \gUpd + \gS\T \Sum\T \gB \Sum \gS \\
\grad_\q \llambda\T \btau &= \gF\T \gOmega  + \gZ\T \gPsid + \gH\T \gPsidd \\
\grad_\qd \llambda\T \btau &= \gH\T \gUpd + \gZ\T \gS
\end{align}

\noindent {\em Second-Order}

\begin{align}
    \HessD{\llambda\T\!\btau}{\qd}  &= \gS\T \Sum\T \gD\T \Sum \gS + \gS_{\gH}\T (\Sum + \Sumt) \gS \\
     \Hess{\llambda\T\!\btau}{\q}{\qd} 
       &= \gOmega\T [\Sum\T \gM \Sum \gUpd + \Sum\T \gB \Sum \gS] +\gS_{\gZ}\T \Sumt \gS \nonumber \\
         &~~~ + \gPsid\T \Sum\T \gD\T \Sum \gS + \gS_{\gH} \T \Sumt \gUpd + 2 \gPsid_{\gH}\T \Sumt \gS \\
\Hess{\llambda\T\!\btau}{\q}{\q} 
    &= \gS_\gF \T \Sum \gOmega + \gOmega\T \SumtT \gS_\gF \nonumber \\
    &~~~+ \gS_\gZ\T \Sum \gPsid + \gPsid\T \SumtT \gS_\gZ \nonumber \\
    &~~~+ \gS_\gH\T \Sum \gPsidd + \gPsidd\T \SumtT \gS_\gH \nonumber \\
    &~~~+ \gOmega\T \Sum\T \gB \Sum \gPsid + \gPsid\T \Sum\T \gB\T \Sum \gOmega \nonumber \\
    &~~~+ \gOmega\T \Sum\T \gM \Sum \gPsidd + \gPsidd\T \Sum\T \gM \Sum \gOmega \nonumber \\
    &~~~+ 2 \gPsid_\gH\T \Sum \gPsid + \gPsid\T \Sum\T \gD\T \Sum \gPsid \\
\Hess{\llambda\T\!\btau}{\q}{\qdd}
    &= \gOmega\T \Sum\T \gM \Sum \gS + \gS_\gH\T \Sumt \gS
\end{align}

All of these relationships are empirically verified using the complex step method in the companion {\sc Matlab} script~\cite{spatialv2ext} (\href{https://github.com/ROAM-Lab-ND/spatial_v2_extended/blob/23abec6e6157b3f6f46bbd884296696b79deac10/v3/unit_tests/UnitTest_SecondOrderDerivation.m}{link}).

\end{document}